\documentclass[wcp]{jmlr}

\usepackage{lineno}

\makeatletter
\let\Ginclude@graphics\@org@Ginclude@graphics
\makeatother

\jmlryear{2026}
\jmlrproceedings{Preprint}{Preprint}

\usepackage{booktabs}
\usepackage{enumitem}
\usepackage{tikz}
\usetikzlibrary{arrows.meta}

\title{Credit-Guided Scaffolding for Reinforcement Learning of LLM Reasoning}

\author[Lu et al.]{\Name{Guangming Lu} \Email{glu@linkedin.com}\\
\Name{Huimin Han} \Email{huhan@linkedin.com}\\
\Name{Cong Feng} \Email{cofeng@linkedin.com}\\
\Name{Mengyin Lu} \Email{melu@linkedin.com}\\
\Name{Yu Sun} \Email{ysun1@linkedin.com}\\
\addr LinkedIn Corporation}

\begin{document}

\makeatletter
\let \@jmlrpages \@empty
\makeatother

\maketitle

\begin{abstract}
Reinforcement learning with verifiable rewards (RLVR) has become the dominant paradigm for eliciting sophisticated reasoning in large language models, but it often suffers from low sample efficiency when the initial policy struggles to explore high-reward trajectories: on the hardest problems---those where the base policy rarely produces a correct rollout---few positive trajectories are sampled, on-policy updates have little successful behavior to amplify, and the student effectively stops improving on the problems that most require improvement. We address this sample-efficiency bottleneck through scaffolding: during training we transiently expose the student to a portion of a stronger teacher's correct reasoning, and gradually withdraw that scaffolding so that the final stage of training is plain RL under the verifiable reward alone. The scaffolding restores a learning signal on problems where the verifiable reward by itself provides little, while the fading schedule ensures the converged policy is still trained against the verifiable objective. We call this framework Credit-Guided Scaffolding (CGS). On a constructed strict-difficulty subset of MATH, CGS reaches $15.37\%$ test-hard accuracy---$+12.2$~pp over outcome-only GRPO ($3.17\%$), and $+1.2$~pp over SFT followed by outcome GRPO ($14.21\%$).
\end{abstract}

\begin{keywords}
Reinforcement learning; large language models; reasoning; scaffolding; credit assignment
\end{keywords}

\section{Introduction}

Recent advances in large language model (LLM) post-training have increasingly relied on reinforcement learning (RL) with verifiable rewards (RLVR) to elicit sophisticated reasoning behaviors \citep{deepseek2025r1, shao2024deepseekmath, ouyang2022instructgpt}. While RL enables the emergence of complex reasoning patterns---long chains of thought, self-correction, case analysis---it often suffers from low sample efficiency when the initial policy struggles to explore high-reward trajectories. The verifiable reward (correct vs.\ incorrect final answer) carries no signal between the question and the final token, and on the hardest problems---those where the base policy rarely produces a correct rollout---on-policy training observes few successful trajectories and effectively stops improving on them.

Recovering signal on these hard problems therefore requires support from a source the base policy does not already contain. The natural such source is a stronger teacher \citep{magister2023teaching, hsieh2023distilling, deepseek2025r1}, but how to provide teacher-derived support so that it (i) supplies a useful learning signal on exactly the problems where the verifiable reward does not, and (ii) does not bias the trained policy away from the verifiable objective is an open question. Uniform supervised fine-tuning on teacher rollouts \citep{magister2023teaching, hsieh2023distilling, mukherjee2023orca} answers (i) at the cost of (ii)---it imitates a routine arithmetic substep and a decision-critical case-split with equal weight and, on long chains, under-supervises the few steps that actually decide the outcome. Process reward models \citep{lightman2024verify, wang2024mathshepherd} score the student's intermediate steps but require a separately trained critic, and they still rely on the student's own rollouts containing some success signal to verify.

We propose Credit-Guided Scaffolding (CGS), a framework that addresses this failure mode by providing the student with carefully chosen scaffolding drawn from a stronger teacher's trajectories. By scaffolding we mean a partial supply of a teacher's correct reasoning. The scaffolding bridges the student to parts of a correct trajectory it could not easily reach unaided: on-policy RL again observes successful  outcomes on problems on which pure outcome RL would otherwise observe few or no successful rollouts, and a learning signal is restored. Because the scaffolding is faded during the training process, the converged policy is still trained against the original objective.

To choose informative scaffolding, we identify which steps of a teacher trajectory most distinguish success from failure via a critic-free contrastive signal: at each step position we compare the teacher's correct and incorrect rollouts and score the step by their dissimilarity---the Step-level Contrastive Divergence (SCDC). The resulting credit profile yields a high-credit prefix per problem (top-$\alpha$ cumulative credit) that serves as the student's scaffolding.

The scaffolding is supplied during training---both as a prefix the student's rollouts are conditioned on and as a teacher-coherent reward---and is gradually faded out, so the converged policy is trained against the verifiable reward alone. The pedagogical analogue---supportive scaffolding provided to the learner and then withdrawn before unaided practice---is the spirit of the ``fading scaffolds'' principle of \citet{wood1976scaffolding} and \citet{vygotsky1978mind}.

Empirically, on a strict-difficulty subset of MATH, CGS reaches $15.37\%$ test-hard accuracy---$+12.2$~pp over outcome-only GRPO ($3.17\%$), and $+1.2$~pp over SFT followed by outcome GRPO ($14.21\%$).

Our main contributions are as follows.
\begin{enumerate}[itemsep=2pt,parsep=0pt,topsep=4pt]
    \item We propose Credit-Guided Scaffolding (CGS), a framework that addresses RLVR's sample-efficiency bottleneck on hard problems by transiently exposing the student to portions of a stronger teacher's correct reasoning during training and fading that scaffolding so the final stage trains against the verifiable reward alone.
    \item We introduce Step-level Contrastive Divergence (SCDC), a critic-free contrastive credit signal that localizes which parts of teacher reasoning are most informative as scaffolding.
    \item We evaluate CGS on a strict-difficulty subset of MATH. The results show that, in the situation where the verifiable reward alone is uninformative, teacher-derived scaffolding can restore a learning signal and that outcome-only RL on top of the resulting initialization is what unlocks the previously unsolvable problems.
\end{enumerate}

\section{Related Work}

\paragraph{Reinforcement learning with verifiable rewards.}
PPO \citep{schulman2017ppo} underpins the RLHF pipeline of \citet{ouyang2022instructgpt}, which scaled outcome-style human feedback to instruction-tuned LLMs. Direct alternatives such as DPO \citep{rafailov2023dpo} avoid an explicit reward model. For mathematical reasoning, \citet{cobbe2021gsm8k} introduced GSM8K together with verifier-based reranking, motivating verifiable-reward training. GRPO \citep{shao2024deepseekmath} replaces the value function with group-relative advantages and is the algorithmic basis for DeepSeek-R1 \citep{deepseek2025r1}, which shows that long chain-of-thought reasoning can be elicited end-to-end from a base model with verifiable rewards alone (RLVR). The strict-difficulty setting we study in Section~\ref{sec:main_results} is the empirical limit of this paradigm: when every sampled base-policy rollout fails ($\text{pass} = 0/k$), no positive trajectory is observed in the rollout group, and on-policy training receives essentially no informative signal on these problems for the duration of the run.

\paragraph{Sample efficiency and exploration in RLVR.}
A growing line of work observes that group-relative methods discard learning signal precisely on the hardest problems, where exploration is most needed. \citet{shao2024deepseekmath} note that GRPO's group baseline yields zero advantage when all rollouts in a group share the same reward; subsequent work has tried to recover gradient on these ``zero-advantage'' groups by shaping advantages \citep{guo2025spo, peng2026hiper}, by mining verified critical steps \citep{li2026cso}, or by adding multi-granularity preference signals \citep{gao2026hpl}. These methods all keep the policy as the sole source of trajectories: when the policy cannot produce a correct rollout, no internal manipulation of advantages can synthesize one. Our framework is complementary: rather than re-weighting a degenerate gradient, we use a stronger teacher's trajectories to (i) initialize the policy into a region where positive samples become reachable and (ii) supply a dense, teacher-coherent reward signal during RL.

\paragraph{Step-level credit assignment.}
A complementary line localizes which reasoning steps deserve learning signal. \citet{uesato2022solving} contrast process- and outcome-based feedback for math, finding that the two reach comparable final-answer accuracy but that process supervision yields markedly fewer reasoning-trace errors. \citet{lightman2024verify} train a process reward model on PRM800K, their dataset of step-level human labels, scoring each reasoning step, and Math-Shepherd \citep{wang2024mathshepherd} produces step-level labels automatically via Monte-Carlo rollouts. More recent RL methods inject step-level credit directly into the policy gradient: SPO \citep{guo2025spo} uses low-probability tokens as segment cutpoints to estimate segment-level advantages, HiPER \citep{peng2026hiper} separates planning from execution with hierarchical advantages, HPL \citep{gao2026hpl} combines multi-granularity preference signals, and CSO \citep{li2026cso} focuses supervision on verified critical steps and matches uniform-supervision baselines while supervising only 16\% of steps. Most of these methods compute credit within the student's own rollouts (self-improvement); our SCDC instead computes credit between correct and incorrect teacher trajectories, then transfers it to the student through a credit-weighted offline policy initialization.

\paragraph{Trajectory-level distillation.}
Knowledge distillation from a teacher to a smaller student dates back to soft-target matching \citep{hinton2015distilling} and was extended to autoregressive sequence prediction by \citet{kim2016sequence}. For LLM reasoning, the dominant pattern is to sample teacher chain-of-thought trajectories and fine-tune the student on them: \citet{magister2023teaching} demonstrate that this transfers reasoning to small models, and \citet{hsieh2023distilling} show that distilling step-by-step explanations beats matching only final answers. Orca \citep{mukherjee2023orca} scales the same recipe to GPT-4-style explanation traces. In agent settings, FireAct \citep{chen2023fireact} and LUMOS \citep{yin2024lumos} fine-tune on filtered teacher trajectories; ReST-meets-ReAct \citep{aksitov2023rest} iterates filtering with self-improvement. These methods supervise every step uniformly and treat the student's training objective as imitation, not RL: the trained student is optimized to match teacher tokens rather than to maximize the verifiable reward, and there is no mechanism to correct the student if uniform imitation drives it toward teacher patterns that are suboptimal for the reward. We instead use teacher trajectories within an RL pipeline---as a credit-weighted, prefix-localized offline policy initialization---so that on-policy training runs as plain outcome-reward GRPO and the converged policy is trained against the verifiable reward.

\paragraph{Cognitive scaffolding.}
The Zone of Proximal Development \citep{vygotsky1978mind} and the ``fading scaffolds'' principle of \citet{wood1976scaffolding} predate ML by decades but motivate the design space we explore: a scaffold is most effective when it covers exactly the substeps a learner cannot yet execute, and when it is gradually withdrawn. Curriculum learning \citep{bengio2009curriculum} embodies a related idea at the data level (easier examples first); our framework instead modulates the scaffold within each example, per problem, based on a measurable credit signal, and withdraws it by distilling it into the student offline before on-policy RL begins.

\section{Method}

\begin{figure}[t]
\centering
\resizebox{\textwidth}{!}{%
\begin{tikzpicture}[
  font=\footnotesize,
  card/.style={draw, rounded corners=2pt, align=center, inner sep=3pt, line width=0.5pt},
  header/.style={rounded corners=3pt, align=center, font=\small\bfseries, text=white, inner sep=3pt, minimum height=6.5mm},
  good/.style={card, fill=green!12, draw=green!55!black},
  bad/.style={card, fill=red!10, draw=red!55!black},
  tch/.style={card, fill=blue!12, draw=blue!50!black},
  post/.style={card, fill=orange!20, draw=orange!75!black},
  form/.style={card, fill=yellow!20, draw=yellow!60!black},
  fade/.style={card, fill=red!12, draw=red!55!black},
  note/.style={align=center, font=\scriptsize\itshape, text=black!55},
  ar/.style={-{Stealth[length=1.8mm]}, semithick, black!70},
  big/.style={-{Stealth[length=3mm]}, line width=1.2pt, black!50},
  cell/.style={draw, minimum width=0.55cm, minimum height=0.5cm, inner sep=0pt, font=\scriptsize},
]
\fill[violet!7, rounded corners=8pt] (-0.1,0.15) rectangle (7.0,8.8);
\draw[violet!30, rounded corners=8pt, line width=0.6pt] (-0.1,0.15) rectangle (7.0,8.8);
\fill[teal!7, rounded corners=8pt] (7.4,0.15) rectangle (13.4,8.8);
\draw[teal!35, rounded corners=8pt, line width=0.6pt] (7.4,0.15) rectangle (13.4,8.8);
\fill[blue!7, rounded corners=8pt] (13.8,0.15) rectangle (23.5,8.8);
\draw[blue!30, rounded corners=8pt, line width=0.6pt] (13.8,0.15) rectangle (23.5,8.8);
\node[header, fill=violet!70, minimum width=6.8cm] at (3.45,8.45) {1.\ \ Step-level Contrastive Divergence};
\node[header, fill=teal!65, minimum width=5.7cm] at (10.4,8.45) {2.\ \ Scaffold construction};
\node[header, fill=blue!65, minimum width=9.4cm] at (18.65,8.45) {3.\ \ Training (scaffold faded)};
\node[tch, minimum width=6.4cm] (teach) at (3.5,7.3) {Teacher $\pi_T$: sample $M$ rollouts on problem $x$};
\node[note] at (1.0,6.5) {correct $\tau^{+}$};
\foreach \i in {1,...,5}{\node[cell, fill=green!14, draw=green!55!black] at ({1.9+\i*0.6},6.5) {$S_{\i}$};}
\node[note] at (1.0,5.9) {incorrect $\tau^{-}$};
\foreach \i in {1,...,5}{\node[cell, fill=red!12, draw=red!55!black] at ({1.9+\i*0.6},5.9) {$S_{\i}$};}
\node[form, minimum width=5.2cm] (dk) at (3.5,4.55) {$d_k = 1-\dfrac{|\mathcal{T}^{+}_k\cap\mathcal{T}^{-}_k|}{|\mathcal{T}^{+}_k\cup\mathcal{T}^{-}_k|}$};
\node[note] at (3.5,3.4) {step-credit profile $\hat d_k$};
\draw[black!50] (1.4,1.0) -- (5.6,1.0);
\foreach \i/\h in {0/0.45,1/1.5,2/0.85,3/1.75,4/0.65,5/0.35}{
  \fill[violet!55] ({1.6+\i*0.66},1.0) rectangle ({1.6+\i*0.66+0.46},{1.0+\h});}
\node[note] at (3.5,0.6) {step position $k\rightarrow$};
\draw[ar] (teach) -- (3.5,6.85);
\draw[ar] (3.5,5.55) -- (dk) node[midway,right,note]{contrast at each $k$};
\draw[ar] (dk) -- (3.5,3.6);
\node[note] at (10.4,7.68) {split correct $\tau_T$ at credit fraction $\alpha$};
\foreach \i/\x in {1/8.6,2/9.2,3/9.8}{\node[cell, fill=blue!20, draw=blue!55!black] at (\x,6.6) {$S_{\i}$};}
\foreach \i/\x in {4/10.4,5/11.0,6/11.6}{\node[cell, fill=orange!22, draw=orange!75!black] at (\x,6.6) {$S_{\i}$};}
\node[cell, fill=orange!22, draw=orange!75!black] at (12.2,6.6) {$\cdots$};
\draw[red!70, dashed, thick] (10.1,6.15) -- (10.1,7.05) node[above,font=\scriptsize,text=red!70!black]{$j_P$};
\node[tch, fill=blue!18, minimum width=2.2cm, minimum height=1.0cm] (Pbox) at (9.0,5.0) {Prefix $P$\\high-credit\\scaffold};
\node[post, minimum width=2.2cm, minimum height=1.0cm] (Qbox) at (11.8,5.0) {Postfix $Q$\\bridge-reward\\target};
\draw[ar] (9.0,6.35) -- (Pbox);
\draw[ar] (11.6,6.35) -- (Qbox);
\node[form, minimum width=4.8cm] at (10.4,3.3) {$j_P=\arg\min_j\,\bigl|\sum_{k\le j}\hat d_k-\alpha\bigr|$};
\node[tch, minimum width=6.6cm] (warm) at (18.6,7.3) {Warm-up: distill prefix $P$ into the student (credit-weighted top-$k$ KL)};
\node[cell, fill=black!8, minimum width=0.7cm] at (16.1,5.85) {$x$};
\node[cell, fill=blue!20, draw=blue!55!black, minimum width=1.8cm] at (17.35,5.85) {prefix $P$};
\node[cell, fill=green!16, draw=green!55!black, minimum width=3.2cm] at (19.85,5.85) {student rollout $\tau_S$};
\node[form, minimum width=5.6cm] (rew) at (18.6,4.35) {$R_{\text{bridge}}=R(\tau_S,y^{*})+\lambda\, b(\tau_S;Q)$};
\node[fade, minimum width=6.6cm] (fd) at (18.6,3.05) {fade the prefix out of the prompt (and $\lambda\!\to\!0$) over stages};
\node[good, minimum width=8.0cm] (final) at (18.6,1.7) {Converged $\pi_S$: final stage uses $x$ alone under reward $R$};
\draw[ar] (warm) -- (18.6,6.2);
\draw[ar] (18.6,5.5) -- (rew) node[midway,right,note]{$\tau_S\sim\pi_S(\cdot\mid x,P)$};
\draw[ar] (rew) -- (fd);
\draw[ar] (fd) -- (final);
\draw[big] (7.0,4.6) -- (7.4,4.6);
\draw[big] (13.4,4.6) -- (13.8,4.6);
\end{tikzpicture}}
\caption{Overview of Credit-Guided Scaffolding (CGS). \textbf{(1)}~SCDC scores each teacher step by the contrastive divergence $d_k$ between correct and incorrect rollouts, giving a per-problem step-credit profile $\hat d_k$. \textbf{(2)}~The correct trajectory is split by cumulative credit at fraction $\alpha$ into a high-credit prefix $P$ (scaffold) and a postfix $Q$ (bridge-reward target). \textbf{(3)}~$P$ is distilled into the student offline (credit-weighted top-$k$ KL) \emph{and} prepended to the prompt as the rollout condition, so the student continues from $(x,P)$ as $\tau_S\sim\pi_S(\cdot\mid x,P)$; the bridge-augmented reward $R_{\text{bridge}}=R+\lambda\, b(\tau_S;Q)$ adds a teacher-coherent process signal, and the prefix (together with $\lambda$) is faded out over stages so the converged policy is trained on $x$ alone under the verifiable reward $R$.}
\label{fig:overview}
\end{figure}
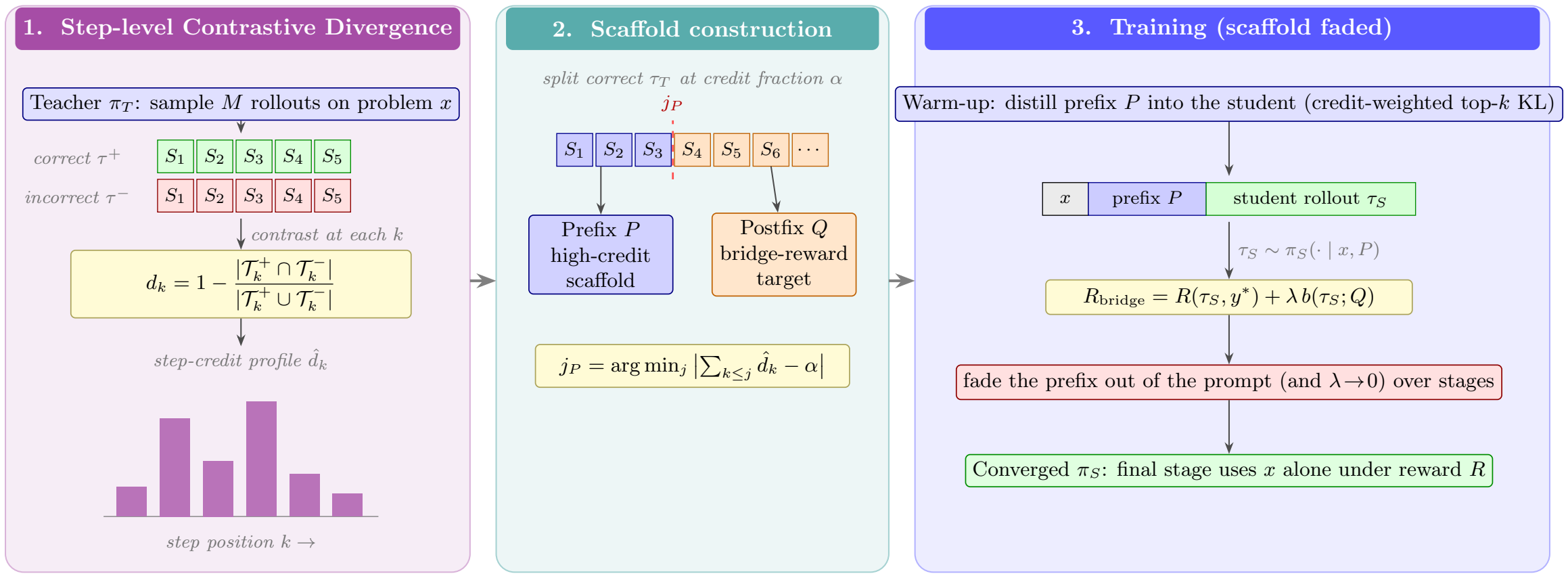

We approach sample-efficient RLVR as the problem of identifying which part of a stronger teacher's trajectory is most useful as scaffolding for the student and how to provide that scaffolding so that the converged policy is still optimized for the verifiable reward. Section~\ref{sec:credit} formalizes a step-level credit that localizes informative regions of teacher trajectories; Section~\ref{sec:anchor} extracts a high-credit prefix and a complementary postfix, uses the prefix both as an offline warm-up and as a rollout-time condition in the prompt that is faded away during on-policy RL, and uses the postfix as a teacher-coherent bridge reward, so that the converged policy is trained against the verifiable reward alone. Figure~\ref{fig:overview} summarizes the full pipeline.

\subsection{Problem Formulation}
\label{sec:problem}

We consider RL fine-tuning of an autoregressive student policy $\pi_S(\cdot \mid x; \theta)$ on a dataset $\mathcal{D} = \{(x_i, y_i^*)\}$ of reasoning problems with ground-truth final answers. For a problem $x$ the student samples a trajectory $\tau \sim \pi_S(\cdot \mid x; \theta)$---a sequence of reasoning tokens followed by a final answer $y(\tau)$---and a verifiable reward
\begin{equation}
\label{eq:reward}
R(\tau, y^*) = \mathbf{1}\!\left[y(\tau) = y^*\right] \in \{0, 1\}
\end{equation}
is observed only at the end of $\tau$; no intermediate signal is available between the question and the final answer. The training objective is the expected reward
\begin{equation}
\label{eq:obj}
J(\theta) \;=\; \mathbb{E}_{(x, y^*) \sim \mathcal{D}}\;\mathbb{E}_{\tau \sim \pi_S(\cdot \mid x; \theta)} \big[R(\tau, y^*)\big].
\end{equation}

To recover a learning signal in this situation, we assume access to a stronger teacher policy $\pi_T$ from which we can sample a small number $M$ of teacher trajectories $\tau_T \sim \pi_T(\cdot \mid x)$ per problem. Our goal is a training procedure that uses $\pi_T$ during training to produce a converged $\pi_S$ that maximizes $J(\theta)$ in (\ref{eq:obj}).

\subsection{Step-Level Credit via Contrastive Divergence}
\label{sec:credit}

For each problem $x$, we generate $M$ teacher trajectories $\{\tau_1, \ldots, \tau_M\}$ with temperature sampling (we use $M = 16$ in all experiments). Each trajectory is split into steps $\tau = [S_1, S_2, \ldots, S_{K(\tau)}]$ using double-newline as the step delimiter, and classified as correct ($\tau^+$) or incorrect ($\tau^-$) by final-answer matching against the reference.

We compute a Step-level Contrastive Divergence (SCDC) score for each step position $k$:
\begin{equation}
    d_k = 1 - \frac{|\mathcal{T}^+_k \cap \mathcal{T}^-_k|}{|\mathcal{T}^+_k \cup \mathcal{T}^-_k|},
\end{equation}
where $\mathcal{T}^+_k = \{\phi(S^{(\tau)}_k) : \tau \in \tau^+,\ k \le K(\tau)\}$ collects the canonical step representations $\phi(S^{(\tau)}_k)$ (defined below) over correct trajectories long enough to have a step at position $k$, $\mathcal{T}^-_k$ is defined analogously over $\tau^-$, and intersection and union are multiset operations under the equivalence $\phi(S_1) = \phi(S_2)$. A high $d_k$ marks step $k$ as a critical divergence point between success and failure. We refer to $d_k$ as the step credit because it quantifies each step's contribution to distinguishing success from failure---a contrastive proxy for outcome-level credit assignment. Throughout the paper we work with the normalized cumulative profile $\hat{d}_k = d_k / \sum_{k'} d_{k'}$, $\sum_k \hat{d}_k = 1$.

\paragraph{Canonical step representation.}
Raw step strings between two rollouts could differ even when the underlying reasoning is the same, so we reduce each step $S$ to a canonical form $\phi(S)$ before set comparison: $\phi(S)$ extracts a small set of normalized tokens from $S$ (numerical literals, LaTeX-canonicalized expressions, and a few structural keywords such as ``so'' or ``therefore''). After canonicalization, repeated reasoning patterns---e.g., setting up the same equation or computing the same numerical sub-result---collapse to identical $\phi(\cdot)$ values, and $|\mathcal{T}^+_k \cap \mathcal{T}^-_k|$ is non-degenerate at most positions.

\subsection{Scaffold Construction}
\label{sec:anchor}

The scaffold of a problem $x$ consists of two parts of the teacher's correct trajectory: a high-credit prefix $P$ that the student is given as context, and the complementary postfix $Q$ that the teacher continues to a correct answer. We split $\tau_T = [S_1, \ldots, S_K]$ by cumulative SCDC credit at a target fraction $\alpha$:
\begin{equation}
    j_P = \arg\min_j \left| \sum_{k=1}^{j} \hat{d}_k - \alpha \right|,
\end{equation}
and define
\begin{align}
    P &= [S_1,\; \ldots,\; S_{j_P}], \label{eq:prefix}\\
    Q &= [S_{j_P+1},\; \ldots,\; S_{K}]. \label{eq:postfix}
\end{align}
The scaffold of problem $x$ is the pair $(P, Q)$. The split is adaptive: $j_P$ is set by the shape of $\hat{d}_k$ on each problem rather than by a uniform fraction of trajectory length. Under a flat credit profile $j_P \approx \alpha K$; under a peaked profile $j_P$ can be substantially below $\alpha K$.

\subsection{Using the Scaffold}
\label{sec:bridge}

The prefix $P$ and postfix $Q$ play distinct, complementary roles in training. Conceptually, every student rollout at training time is conditioned on $(x, P)$ rather than on $x$ alone, and the postfix $Q$ supplies a teacher-coherent process signal that complements the binary outcome reward.

\paragraph{Prefix as rollout-time condition.}
At training time we want the student to sample
\begin{equation*}
    \tau_S \,\sim\, \pi_S(\,\cdot \mid x, P\,),
\end{equation*}
so that the rollout starts on the high-credit part of a correct teacher trajectory rather than from scratch on a problem the base policy fails. The prefix plays two complementary roles. First, during on-policy rollouts we prepend $P$ to the prompt, so the student samples $\tau_S \sim \pi_S(\cdot \mid x, P)$ and continues from a correct trajectory it could not reach unaided. Second, before any RL we distill $P$ into the student so that it can follow this high-credit reasoning coherently, matching the teacher's next-token distribution at every prefix token via a credit-weighted top-$k$ KL:
\begin{equation}
\label{eq:phaseA}
    \mathcal{L}_{\text{init}} = \sum_{t \,\in\, P} w_t \cdot \mathrm{KL}\!\Big(\pi_T(\cdot \mid \tau_{T,<t}) \,\Big\|\, \pi_S(\cdot \mid \tau_{T,<t})\Big),
\end{equation}
where $w_t$ is the SCDC credit of the step containing token $t$ and the KL is over the teacher's top-$k$ token support ($k = 20$ in our experiments). Keeping $P$ in the prompt at evaluation time---where only $x$ is given---would create a train--test mismatch, so the prefix is faded out of the prompt over the course of training (\textbf{Fading} below), and the final stage conditions on $x$ alone.

\paragraph{Postfix as bridge reward target.}
During on-policy GRPO training, we use the postfix $Q$ as a teacher-coherent reference: if a student rollout $\tau_S$ stays on the teacher's success manifold, the teacher should still be able to complete $Q$ from it with high probability. We measure this directly by the per-token-averaged teacher-forced log-likelihood
\begin{equation}
\label{eq:bridge}
    b(\tau_S; x, Q) \;=\; \frac{1}{|Q|} \sum_{t=1}^{|Q|} \log \pi_T\!\big(q_t \,\big|\, x,\, \tau_S,\, q_{<t}\big),
\end{equation}
where $\pi_T$ is the same teacher used to build $P$ and the tokens $q_{<t}$ are teacher-forced. The bridge-augmented GRPO reward is
\begin{equation}
\label{eq:bridge_reward}
    R_{\text{bridge}}(\tau_S, y^*; x, Q, \lambda) \;=\; R(\tau_S, y^*) \;+\; \lambda \cdot b(\tau_S; x, Q),
\end{equation}
clipped at $\lambda \cdot b \ge -10$. The bridge term is critic-free: it is one teacher forward pass per rollout and is consistent by construction with the teacher used in (\ref{eq:phaseA}).

\paragraph{Fading.}
We run on-policy GRPO in stages and withdraw the scaffolding on a schedule: the prefix $P$ supplied in the rollout prompt is progressively shortened until the prompt contains only $x$, and the bridge weight $\lambda$ is decreased to $\lambda = 0$, both reached by the final stage. The converged policy therefore conditions on $x$ alone and is optimized for the verifiable reward $R(\tau_S, y^*)$ rather than for the bridge term or any teacher-supplied prefix.

\section{Experiments}

\subsection{Setup}
\label{sec:setup}

We evaluate on MATH and restrict attention to the strict-difficulty subset defined by base-policy failure: we filter the train and test splits to problems on which the student base fails all $16$ sampled rollouts at temperature 1.0. This yields $3534$ hard problems in total---$2148$ from the train split (used for training) and $1386$ from the test split (held out for evaluation). The filtered subsets are held fixed across all experiments so that comparisons do not leak training information into evaluation. The student is Qwen3-1.7B base; the teacher is a post-trained Qwen3-8B model. The on-policy RL stage uses the GRPO algorithm~\citep{shao2024deepseekmath}; in the full CGS pipeline the reward is $R_{\text{bridge}}$ (\ref{eq:bridge_reward}) with $\lambda$ faded to $0$ by the final stage, so the converged policy is still trained against the verifiable reward $R$.

\subsection{Results}
\label{sec:main_results}

We compare the full CGS pipeline against two reference points: outcome-only GRPO from the base policy, and Standard SFT + RL, a strong teacher-distillation baseline that fine-tunes the student with uniform cross-entropy on the teacher's entire correct trajectory (no prefix/postfix split, no credit weighting, no bridge reward) and then runs outcome-only GRPO. The $0/16$ filters are computed once with the Qwen3-1.7B base model and held fixed across all configurations.

\begin{table}[h]
\centering
\small
\caption{Main results on the strict-difficulty subset of MATH. CGS denotes the full pipeline (Sections~\ref{sec:credit}--\ref{sec:bridge}); Standard SFT + RL is uniform CE on the full teacher answer followed by outcome-only GRPO. $p$-values are from a McNemar test comparing CGS with each baseline on the same $1386$ test-hard problems.}
\label{tab:main_results}
\begin{tabular}{lccc}
\toprule
 & Outcome-only GRPO & Standard SFT + RL & CGS \\
\midrule
Test-hard accuracy & 3.17\%  & 14.21\% & \textbf{15.37\%} \\
$p$-value vs.\ CGS & $<0.001$ & $0.051$ & -- \\
\bottomrule
\end{tabular}
\end{table}

\textbf{Finding.} CGS outperforms outcome-only GRPO by $+12.2$~pp on MATH test-hard and also beats the much stronger Standard SFT + RL baseline by $+1.2$~pp, indicating that the gain over outcome-only RL is not just an effect of any teacher exposure but specifically of the scaffold structure and bridge reward.

\subsection{Ablation Study}
\label{sec:ablation}

We isolate the contribution of each CGS component by removing or replacing one piece at a time and re-running the full pipeline on the MATH strict-difficulty subset. Each row of Table~\ref{tab:ablation} is identical to full CGS except for the noted change.

\begin{table}[h]
\centering
\small
\caption{Component ablations on MATH strict-difficulty subset. Each row removes or replaces a single component of full CGS. ``$\Delta$ vs CGS'' is the test-hard drop relative to the full pipeline. $p$-values are from a McNemar test comparing full CGS with each configuration on the same $1386$ test-hard problems.}
\label{tab:ablation}
\resizebox{\textwidth}{!}{%
\begin{tabular}{llccc}
\toprule
Configuration & Change relative to full CGS & Test hard & $\Delta$ vs CGS & $p$-value \\
\midrule
Full CGS                              & ---                                                & \textbf{15.37\%} & --- & --- \\
$-$ bridge reward                     & on-policy RL uses $R$ only, no $\lambda \cdot b$    & 14.29\%          & $-1.1$ pp & $0.053$ \\
$-$ fading                            & keep prefix in RL prompt, no fading                & 13.28\%          & $-2.1$ pp & $0.002$ \\
$-$ top-$k$ KL                        & replace KL with credit-weighted argmax CE          & 11.98\%          & $-3.4$ pp & $<0.001$ \\
$-$ credit weighting                  & uniform argmax CE on prefix (no credit, no top-$k$) & 9.16\%           & $-6.2$ pp & $<0.001$ \\
$-$ scaffold structure (Std. SFT + RL) & uniform CE on full teacher answer (no prefix/postfix split) & 14.21\% & $-1.2$ pp & $0.051$ \\
$-$ all teacher signal                & outcome-only GRPO from base                        & 3.17\%           & $-12.2$ pp & $<0.001$ \\
\bottomrule
\end{tabular}%
}
\end{table}

Two patterns stand out in Table~\ref{tab:ablation}. Every single-component removal degrades test-hard accuracy, and full CGS beats even Standard SFT + RL---a baseline that uses the same teacher trajectories without any of the scaffold machinery---by $1.2$~pp, on top of the $14.21\%$ that baseline already reaches above the $3.17\%$ outcome-only floor.

The bridge reward, not the warm-up form, is what separates CGS from Standard SFT + RL. CGS without the bridge term and Standard SFT + RL differ only in their warm-up loss---credit-weighted top-$k$ KL on the prefix vs.\ uniform CE on the full teacher answer---yet land within $0.1$~pp of each other ($14.29\%$ vs.\ $14.21\%$); the remaining gain to full CGS therefore comes from the bridge reward in the on-policy stage.

At the prefix-only scale, the warm-up loss form matters, and soft labels and credit weighting contribute independently. Replacing credit-weighted top-$k$ KL with credit-weighted argmax CE costs $2.3$~pp ($14.29\% \to 11.98\%$), and additionally dropping the credit weighting costs a further $2.8$~pp ($\to 9.16\%$). This sensitivity disappears once the warm-up covers every token of the full teacher answer (Standard SFT + RL): the larger supervised footprint compensates for the simpler loss form, matching the top-$k$ KL checkpoint at the warm-up stage.

Fading the prefix out of the prompt matters because of a train--test mismatch. Keeping the prefix in the RL prompt as a fixed scaffold costs $2.1$~pp despite running the same offline warm-up as full CGS: training conditions on \texttt{question + prefix} while evaluation sees \texttt{question} alone. CGS removes the gap by fading the prefix out over training, so its final stage already conditions on \texttt{question} alone, matching evaluation.

No single component accounts for the result. Outcome-only GRPO from the base recovers the full $-12.2$~pp gap, and no individual ablation closes more than a small fraction of this gap---it is the full pipeline, not any one piece, that unlocks these problems.

\section{Conclusion}

We presented Credit-Guided Scaffolding (CGS), a sample-efficient framework for reinforcement learning of LLM reasoning under verifiable rewards. CGS introduces a scaffolding mechanism that transiently exposes the student to the most informative parts of a stronger teacher's correct reasoning, giving it a foothold on problems it could not solve unaided, and then gradually withdraws this support so that the converged policy is trained against the verifiable reward alone. Empirical results demonstrate that CGS restores a learning signal on hard problems where the verifiable reward alone is uninformative, and that the gain is attributable to the scaffolding mechanism rather than to teacher exposure alone. A promising future direction is to update the credit signal online as the student improves, rather than computing it once from a fixed teacher sample.

\section{Limitations}
\label{sec:limitations}

CGS is designed for the setting in which a stronger teacher is available, and it uses teacher trajectories both to build the scaffold and to provide the bridge reward during training. This is a natural assumption for distillation-style pipelines, but it does mean the approach targets problems that lie within the teacher's reach; extending the underlying idea to settings without a readily available teacher is an interesting open direction. Our study also focuses on a strict-difficulty regime, where the base policy rarely succeeds on its own, since this is where teacher-derived scaffolding is most useful; we leave a broader characterization across difficulty levels and model families to future work.

We evaluate CGS on a representative student, teacher, and benchmark, and view wider empirical studies as a natural next step that we expect to reinforce the trends reported here. Promising methodological directions include updating the credit signal online as the student improves rather than computing it once per problem, and replacing the contrastive credit estimate with a learned credit function.

\bibliography{references}

\end{document}